\documentclass{egpubl}
\usepackage{pg2026}
\SpecialIssuePaper
\CGFStandardLicense
\usepackage[T1]{fontenc}
\usepackage{dfadobe}
\usepackage{cite}
\BibtexOrBiblatex
\electronicVersion
\PrintedOrElectronic
\usepackage{graphicx}
\ifpdf \pdfcompresslevel=9 \fi
\usepackage{egweblnk}
\usepackage{hyperref}
\usepackage{textcomp}
\usepackage{amsmath,amsfonts}
\usepackage[ruled,vlined,linesnumbered]{algorithm2e}
\usepackage{array}
\usepackage{textcomp}
\usepackage{url}
\usepackage{verbatim}
\usepackage{multirow}
\usepackage{colortbl}
\usepackage[table]{xcolor}
\usepackage{booktabs}
\usepackage{pifont}
\newcommand{\cmark}{\ding{51}}

\title[FQD-R1]{FQD-R1: Fine-Grained Quality Decision via Ambiguity-Aware Memory and Saliency-Grounded Reasoning}
\author[Tian Qiu et al.]
{\parbox{\textwidth}{\centering
Tian Qiu$^{1,*}$, Baoliang Chen$^{1,*}$, Jiaye Chen$^{1}$, and Jieyu Zhan$^{1,\dagger}$
}
\\
{\parbox{\textwidth}{\centering
$^{1}$School of Computer Science, South China Normal University
}}
}

\begin{document}

\maketitle

\begin{abstract}
Large multimodal models (LMMs) have advanced no-reference image quality assessment (NR-IQA) from simple scalar prediction toward language-guided quality reasoning. However, subtle distortions, localized artifacts, and perceptually similar image pairs still pose important challenges. We attribute this performance gap to underexplored aspects of both the training data distribution and the reasoning behavior of current models. In particular, existing methods tend to underrepresent difficult comparison cases near the decision boundary and rely on predominantly global descriptions that are only loosely connected to localized visual evidence. To address this, we propose a Fine-Grained Quality Decision framework that tackles both issues within a unified reinforcement learning paradigm, and denote the model trained with this framework as FQD-R1. On one hand, the framework improves coverage of hard near-boundary samples through targeted learning mechanisms. On the other hand, it treats localized perceptual evidence as an explicit optimization target, encouraging the model to focus on salient image regions and ground quality judgments in traceable spatial evidence. Extensive experiments across a wide range of distortion scenarios demonstrate significant improvements in fine-grained ranking performance, particularly for cases near decision boundaries where supervision signals are limited under conventional training. FQD-R1 also generalizes well to unseen distortion types and datasets. These results demonstrate that the proposed framework equips FQD-R1 with stronger fine-grained ranking accuracy in challenging near-boundary cases and spatially grounded quality reasoning through saliency-aware supervision.
\ccsdesc[300]{Computing methodologies~Image quality assessment}
\ccsdesc[300]{Computing methodologies~Reinforcement learning}
\ccsdesc[300]{Computing methodologies~Large Language Model}
\printccsdesc
\end{abstract}

\begingroup
\makeatletter
\renewcommand{\thefootnote}{}
\renewcommand{\@makefntext}[1]{\noindent#1}
\makeatother

\footnotetext{%
\makebox[0pt][r]{*\hspace{0.4em}}Equal contribution.\\
\makebox[0pt][r]{\textdagger\hspace{0.4em}}Corresponding author. Email:
\href{mailto:zhanjieyu@scnu.edu.cn}{zhanjieyu@scnu.edu.cn}\\
Project page:
\href{https://github.com/1Ashe/FineQuality-R1/}
{\texttt{https://github.com/1Ashe/FineQuality-R1/}}
}
\endgroup

\begin{figure*}[t]\centering\includegraphics[width=\linewidth]{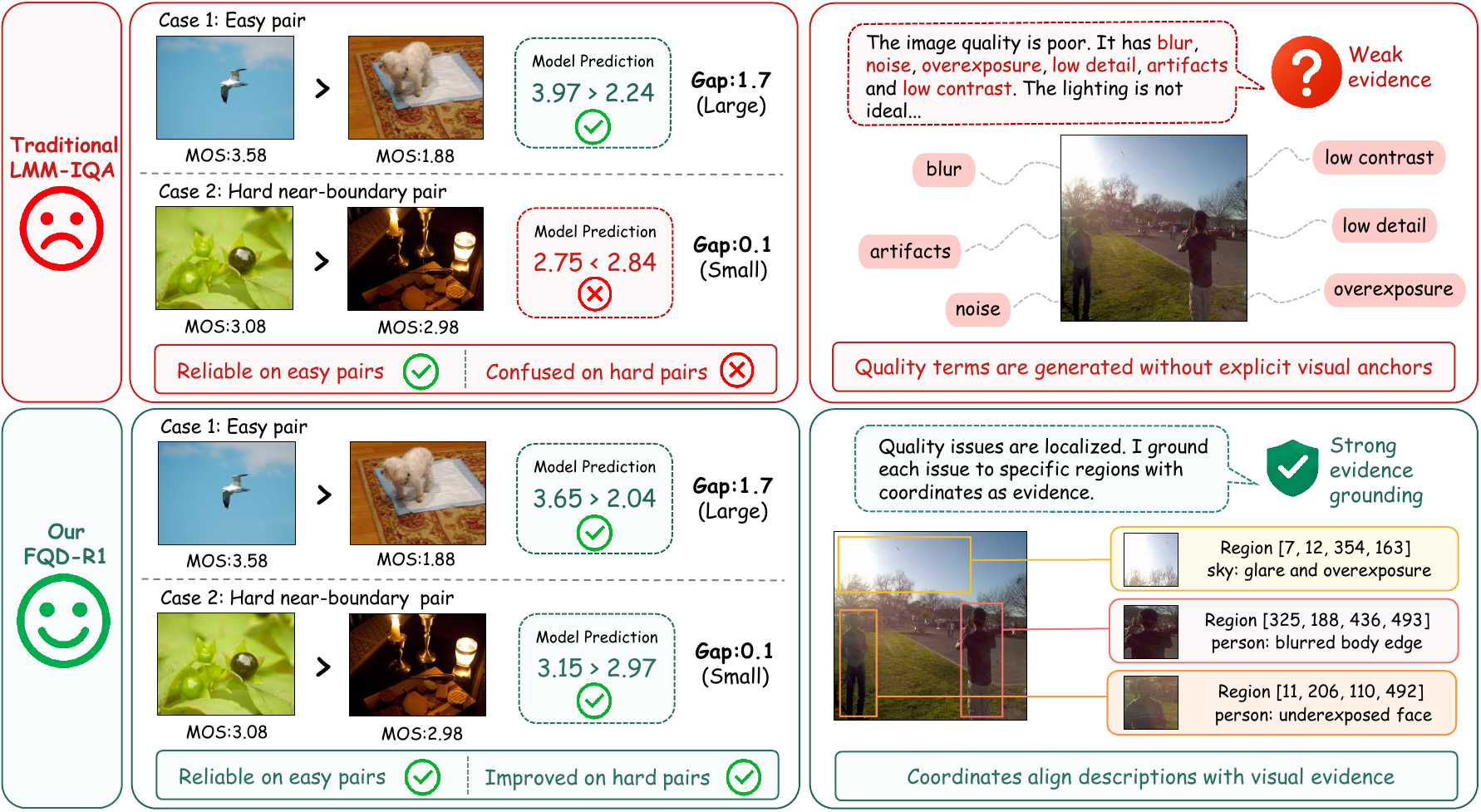}\caption{\label{fig:introduction}Motivation of FQD-R1. Traditional LMM-IQA models can rank easy pairs with large quality gaps, while hard near-boundary pairs and visually anchored explanations remain more challenging. FQD-R1 addresses these aspects by improving boundary discrimination and encouraging coordinate-grounded evidence, yielding more reliable subtle-pair ranking and traceable quality reasoning.}\end{figure*}

\section{Introduction}
No-reference image quality assessment (NR-IQA) has advanced rapidly, progressing from handcrafted natural scene statistics through deep convolutional and transformer architectures~\cite{Su_2020_CVPR,zhang2021uncertainty,ke2021musiq,yang2022maniqa}, and most recently to large multimodal model-based IQA (LMM-IQA), where LMMs predict quality scores with high correlation to human opinion~\cite{wu2024qbench,wu2023qinstruct,wu2023qalign,depictqa_v1,depictqa_v2}. These models can also articulate quality judgments in natural language, offering interpretability beyond conventional scalar regressors. However, reliable IQA requires more than producing a plausible score or a fluent quality description. It also requires fine-grained ranking on hard near-boundary cases and localized perceptual evidence that explains which image regions support the final decision.

Despite recent progress, we argue that high average correlation does not necessarily indicate dependable quality decision-making. As shown in the upper part of Figure~\ref{fig:introduction}, current LMM-IQA methods may rank easy pairs correctly, while practically important cases, including near-boundary quality comparisons and cases with locally confined degradations, remain more challenging. This limitation mainly stems from two gaps. 1) Quality boundary ambiguity. Existing IQA training pairs are often randomly sampled and therefore tend to contain large perceptual gaps, making them easy for models to rank correctly. However, such supervision provides only weak signals for resolving subtle preference relations between images with similar perceptual quality. As a result, models learn coarse quality trends but receive less direct supervision for subtle ranking relations or minor degradation differences, leading to unreliable ranking behavior near the quality decision boundary. 2) Insufficient perceptual evidence grounding. Although recent LMM-IQA models can generate chain-of-thought quality explanations, their reasoning is not always tightly grounded in the image. A model may fluently describe which image regions exhibit better or worse perceptual quality, yet fail to localize these regions precisely or identify the local evidence that supports the final quality judgment. As a result, fluent quality explanations may become weakly grounded descriptions rather than faithful evidence for the predicted score.

These two gaps are inherently connected. A model that struggles with near-boundary quality differences is precisely the model that most needs spatially grounded evidence to make a reliable decision. However, existing methods do not yet jointly embed systematic boundary-focused training and explicit evidence grounding into the optimization objective. To address this problem, we propose a Fine-Grained Quality Decision framework for LMM-IQA, which improves quality decision-making from two complementary perspectives, as summarized in the lower part of Figure~\ref{fig:introduction}. 1) Ambiguity-Aware Memory Learning introduces an adaptive boundary curriculum for hard-sample mining. Instead of relying on random pairs dominated by large quality gaps, it first uses Gaussian sampling localized in Mean Opinion Score (MOS) space to construct mini-batches around perceptually similar images, producing comparison contexts close to the quality boundary. It then uses epoch-level error-memory reweighting as policy-dependent feedback, increasing exposure to near-boundary pairs that remain difficult for the current model. 2) Saliency-Grounded Quality Reasoning encourages the model to support quality judgments with localized perceptual evidence. The policy is prompted to produce coordinate-grounded evidence together with the final score, and the saliency-aware reward optimizes whether this evidence aligns with perceptually meaningful regions while preserving ranking fidelity. We use this framework to train an LMM for fine-grained NR-IQA and refer to the resulting model as FQD-R1 throughout the paper.

These two components move LMM-IQA from high-correlation trend prediction toward evidence-grounded fine-grained decision-making. This paper makes three contributions:
\begin{itemize}
\item We propose a Fine-Grained Quality Decision framework and use it to train FQD-R1 for fine-grained NR-IQA.
\item We introduce ambiguity-aware hard-sample mining to improve sensitivity to subtle near-boundary quality differences.
\item We introduce saliency-grounded reasoning supervision that treats localized perceptual evidence as an explicit optimization target together with ranking fidelity.
\end{itemize}

\begin{figure*}[t]\centering\includegraphics[width=\linewidth]{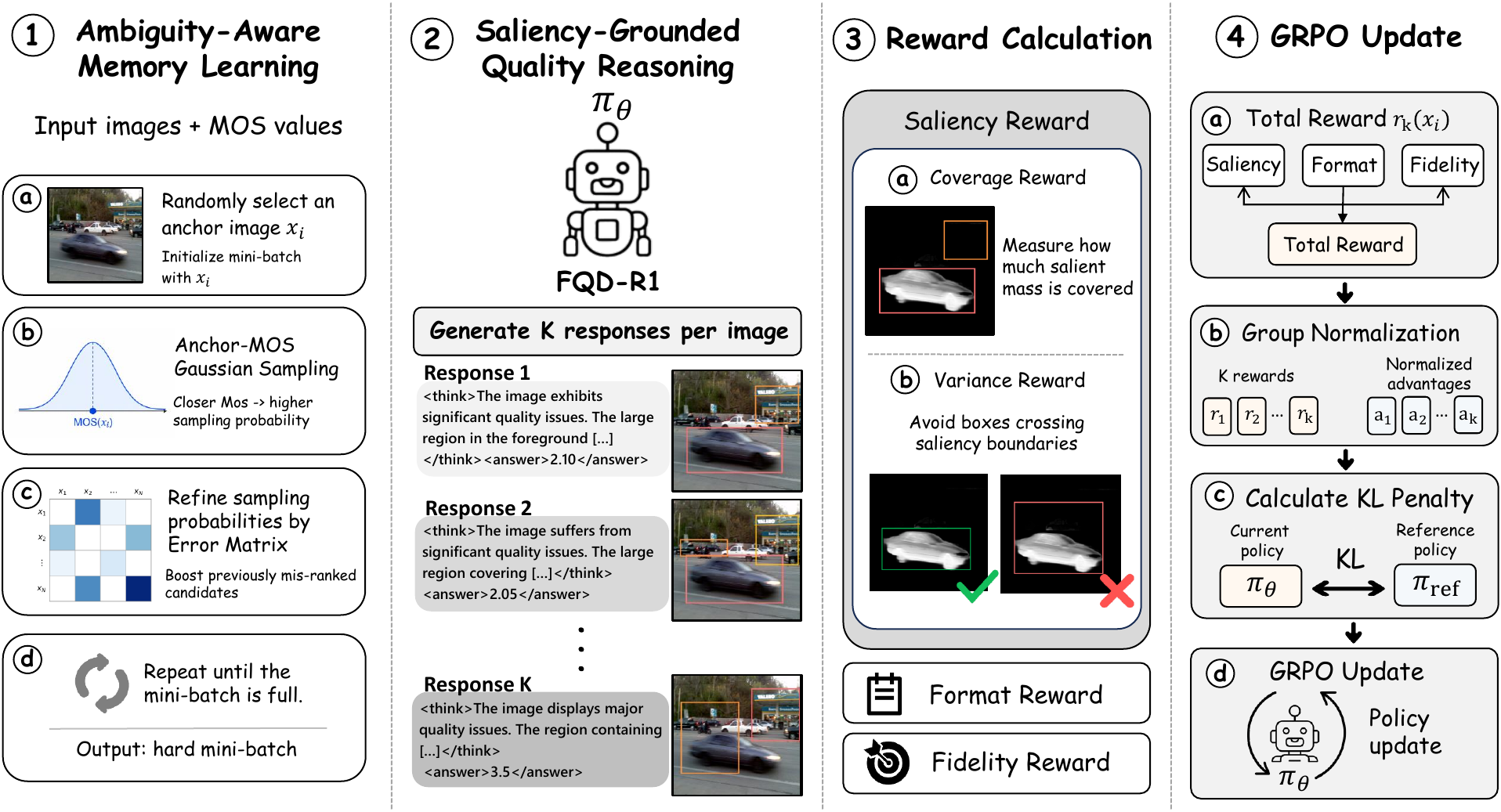}\caption{\label{fig:framework} Overview of the Fine-Grained Quality Decision framework used to train FQD-R1. The framework couples ambiguity-aware memory learning with saliency-grounded quality reasoning in a Group Relative Policy Optimization (GRPO) training loop. It first constructs hard mini-batches using MOS-localized Gaussian neighborhoods, refined by epoch-level error-memory reweighting, then prompts the policy to generate coordinate-grounded quality evidence and scalar scores. The generated responses are optimized with fidelity, format, and saliency rewards, enabling the model to improve near-boundary ranking while grounding each decision in localized perceptual evidence.}\end{figure*}

\section{Related Work}
Early NR-IQA relied on handcrafted natural scene statistics, as exemplified by BRISQUE~\cite{mittal2012no} and NIQE~\cite{mittal2012making}. Deep learning later replaced manual features with learned quality representations, leading to models such as HyperIQA~\cite{Su_2020_CVPR}, UNIQUE~\cite{zhang2021uncertainty}, MUSIQ~\cite{ke2021musiq}, and MANIQA~\cite{yang2022maniqa}. Generalization has also been studied through generalized spatial-temporal representations for no-reference video quality assessment~\cite{chen2022generalized} and monotonic invertible modeling for unified learning from mixed IQA datasets~\cite{chen2025monotonic}. Related hard-sample learning strategies, including curriculum learning and online hard-example mining, emphasize progressively difficult or informative samples during optimization~\cite{bengio2009curriculum,shrivastava2016training}. Despite strong score prediction performance, existing IQA methods remain largely score-centric, while global SRCC and PLCC may overlook local ranking variations that correlation surface~\cite{chen2026global} captures across MOS values and pairwise MOS differences.

With the rise of LMMs, IQA has gradually shifted from score-only prediction to language-guided quality understanding. One line of work focuses on teaching LMMs to produce more accurate scalar quality judgments. LIQE \cite{zhang2023liqe} introduces language-guided quality estimation, while Q-Bench \cite{wu2024qbench} and Q-Instruct \cite{wu2023qinstruct} study how to benchmark and improve low-level visual quality understanding in multimodal foundation models. AGQG~\cite{liao2025plugin} further introduces psychometrics-inspired quality grading. Q-Align \cite{wu2023qalign} further reformulates visual scoring with discrete text-defined levels, and DeQA-Score \cite{deqa_score} improves score regression through score-distribution modeling. Although these methods strengthen the scoring ability of LMMs, their supervision is still mainly centered on the final score rather than the full reasoning process.

Recent work further introduces reinforcement learning into reasoning-based IQA. Policy optimization methods such as PPO~\cite{schulman2017proximal} and GRPO~\cite{deepseek-math} provide the foundation for reasoning-oriented post-training. Q-Insight~\cite{li2025qinsight} shows that GRPO can improve both score prediction and degradation understanding, while VisualQuality-R1~\cite{wu2025visualquality} formulates perceptual quality assessment as reasoning-induced learning to rank. Nevertheless, localized evidence is rarely used as an explicit reinforcement signal, leaving the connection between ranking accuracy and spatially faithful explanation under-explored. Our method addresses this gap by incorporating spatial grounding into the reinforcement learning objective to jointly optimize score ranking and perceptually faithful localized evidence.

\begin{figure*}[t]\centering\includegraphics[width=\linewidth]{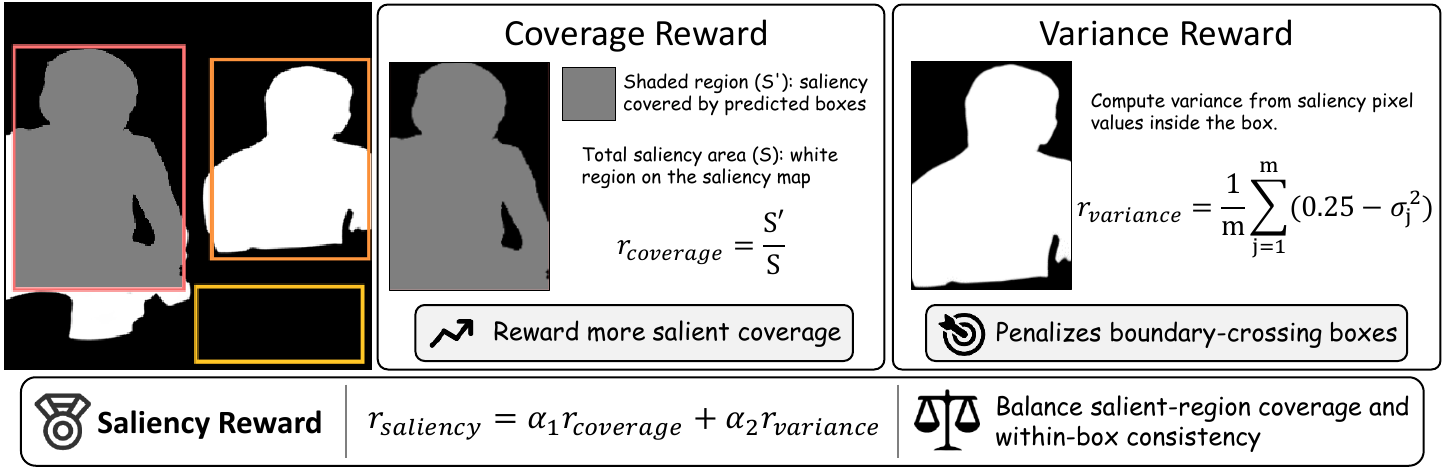}\caption{\label{fig:saliency_reward} Illustration of the saliency reward. Predicted regions are evaluated against the saliency map for the input image. The coverage term rewards boxes covering a larger portion of salient pixels, while the variance term discourages boxes that cross saliency boundaries or cover heterogeneous regions. The final saliency reward combines both terms to favor localized and perceptually meaningful evidence.}\end{figure*}

\section{Method}

\subsection{Problem Formulation}
Given an image $x_i$ and a text prompt $c$, we fine-tune a pre-trained LMM with policy $\pi_{\theta}(\cdot|c, x_i)$ for fine-grained NR-IQA. Different from score-only IQA, our objective is to maintain accurate pairwise quality rankings among near-boundary images while grounding each quality decision in localized visual evidence.

For each training image $x_i$, GRPO samples $K$ responses $o_{i,1}, o_{i,2}, \ldots, o_{i,K}$. Each response is parsed into a scalar quality score $q_{i,k}\in[1,5]$ and a set of evidence boxes $\mathcal{B}_{i,k}=\{b_{i,k,1}, b_{i,k,2}, \ldots, b_{i,k,m_{i,k}}\}$ from the reasoning text. The scores are used to compute ranking-based rewards, while the boxes are used to evaluate whether the reasoning is spatially grounded.

\subsection{Framework Overview}

As illustrated in Figure~\ref{fig:framework}, our framework can be divided into four steps. In Step 1, ambiguity-aware memory learning constructs a hard mini-batch by sampling MOS-neighboring images and emphasizing previously mis-ranked samples. In Step 2, the policy performs saliency-grounded quality reasoning and generates multiple responses for each image, including localized quality evidence and a final score. In Step 3, reward calculation evaluates these responses with fidelity, saliency, and format rewards. In Step 4, rewards are aggregated and used to update the policy with GRPO.

The two core innovations correspond to different parts of the diagram. Ambiguity-aware memory learning mainly acts on Step 1, where hard samples are mined, and connects to the fidelity reward in Step 3, which optimizes near-boundary ranking. Saliency-grounded quality reasoning mainly acts on Step 2, where the model produces coordinate-grounded evidence, and connects to the saliency and format rewards in Step 3, which encourage salient, valid, and well-structured evidence. Finally, Step 4 combines these rewards and uses GRPO to update the model toward both fine-grained quality ranking and spatially grounded reasoning.

\subsection{Ambiguity-Aware Memory Learning}

Corresponding to Step 1 in Figure~\ref{fig:framework}, this component constructs hard comparison mini-batches prior to response generation. It first uses MOS-localized Gaussian sampling to focus on subtle near-boundary pairs, then uses epoch-level error memory to emphasize pairs that the current policy previously mis-ranked.

\begin{figure*}[t]\centering\includegraphics[width=0.8\linewidth]{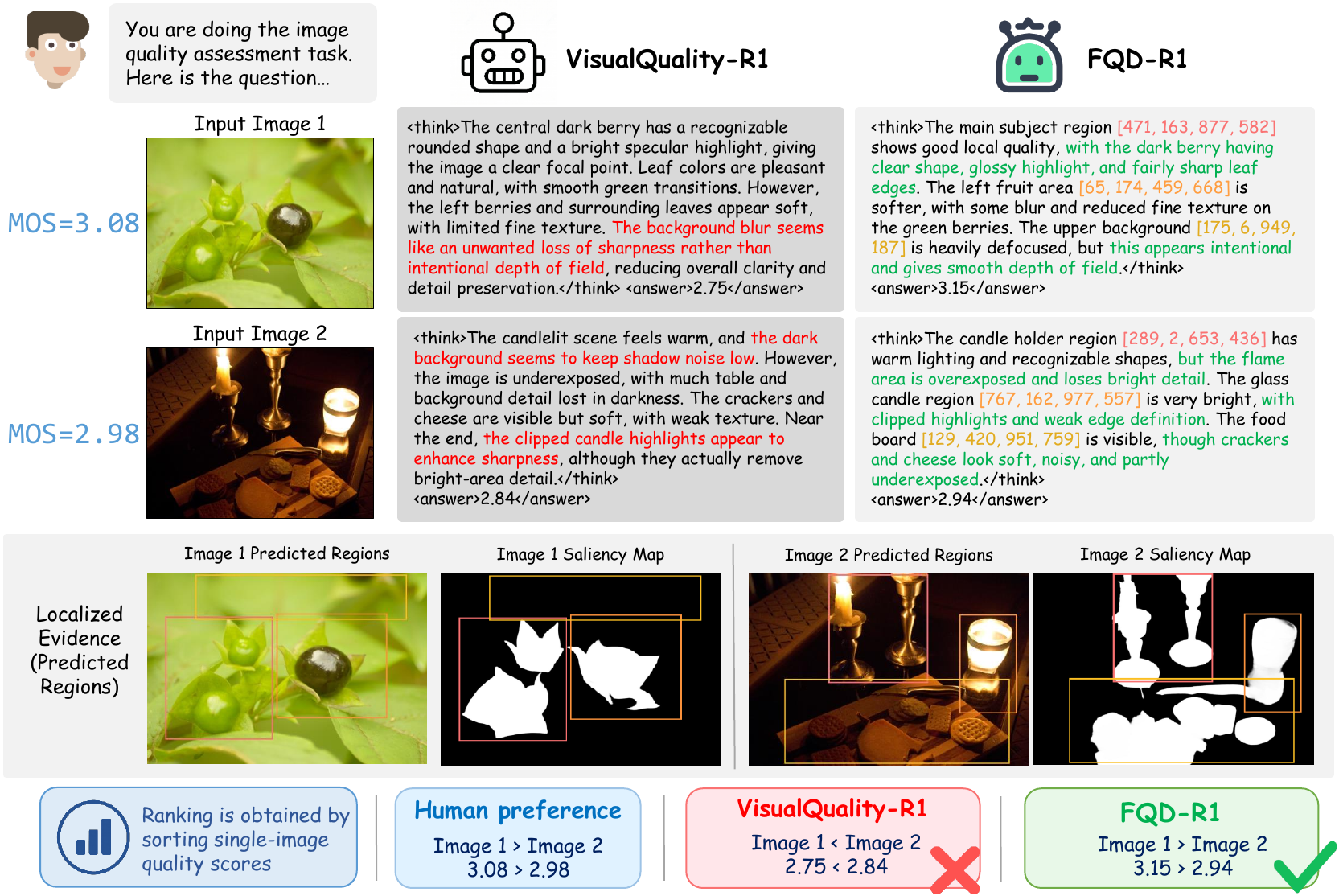}\caption{\label{fig:qualitative_comparison} Qualitative comparison between VisualQuality-R1 and FQD-R1 on a fine-grained near-boundary ranking case. Human scores indicate that Image 1 has slightly higher quality than Image 2, making the ranking decision challenging. In this example, VisualQuality-R1 gives a more global quality description and does not recover the human-preferred order, whereas FQD-R1 produces coordinate-grounded local evidence aligned with saliency regions. By identifying quality-relevant regions and local degradation patterns, FQD-R1 preserves the correct ranking order.}
\end{figure*}

\subsubsection{MOS-Localized Batch Construction}

Random mini-batches often contain large-MOS-gap pairs that are easy to rank and provide limited training signal. Since similar-MOS images are harder and more informative, we construct each mini-batch with Gaussian kernel sampling in MOS space.

Let $B_m$ denote the number of distinct images in a mini-batch. We first select one image $x_{s_1}$ at random, then expand the batch one image at a time. Starting from a randomly selected anchor, we iteratively expand the batch: at each step, one existing member serves as the Gaussian center, and a new image is drawn (without replacement) with probability proportional to its MOS proximity to that center. For a candidate image $x_j$ and center image $x_{s_t}$, the base sampling probability is:
\begin{equation}\label{eq:gaussian_prob} P_t(x_j) \propto \exp\left(-\frac{(\text{MOS}(x_j) - \text{MOS}(x_{s_t}))^2}{2\sigma^2}\right), \end{equation}
where $\sigma$ controls the Gaussian bandwidth. A smaller $\sigma$ concentrates candidates around the center and creates harder pairs, while a larger $\sigma$ preserves diversity. Because centers are chosen from the current mini-batch, the resulting batch forms a local MOS neighborhood rather than a random collection of easy pairs.

\subsubsection{Epoch-Level Error Memory and Error-Aware Reweighting}

Gaussian sampling uses only MOS proximity, so it cannot distinguish informative hard pairs from close pairs that the model already handles reliably. We therefore adjust the sampling probability using ranking mistakes from the previous epoch.

At epoch $e$, the previous-epoch error matrix $E^{(e-1)} \in \mathbb{R}^{N \times N}$ records response-level ranking mistakes, where $N$ is the dataset size. Each entry $E^{(e-1)}_{i,j}$ counts how often image $x_i$ was mis-ranked against image $x_j$. For the $k$-th response of $x_i$, the ranking-error indicator is:
\begin{equation}\label{eq:ranking_error} e_{ij,k}=\mathbb{I}\left[\operatorname{sign}(\operatorname{MOS}(x_i) - \operatorname{MOS}(x_j)) \ne \operatorname{sign}(q_{i,k} - \bar{q}_j)\right]. \end{equation}
Here, $\bar{q}_j=\frac{1}{K}\sum_{\ell=1}^{K}q_{j,\ell}$ is the group-averaged predicted score of $x_j$. Mistakes observed in mini-batches are accumulated into $E^{(e)}$, which becomes the error memory for the next epoch.

During mini-batch construction, each candidate receives a batch-conditioned error score against the selected set $\mathcal{M}$:
\begin{equation}\label{eq:error_list} \ell_j = \sum_{x_u \in \mathcal{M}} E^{(e-1)}_{j,u}, \quad \forall x_j \in \mathcal{D}_{\text{cand}}. \end{equation}
This measures how often candidate $x_j$ was mis-ranked against already selected samples. For example, if three selected samples previously produced 1, 2, and 3 ranking mistakes against $x_j$, then $\ell_j = 6$. Since $\mathcal{M}$ changes after each sampling step, $\ell_j$ is updated throughout batch construction. We normalize these scores as:
\begin{equation}\label{eq:error_weight} w_j = \frac{\ell_j}{\max\left(\sum_{x_u \in \mathcal{D}_{\text{cand}}} \ell_u,\,1\right)}. \end{equation}
If $\sum_{x_u \in \mathcal{D}_{\text{cand}}} \ell_u=0$, then all $w_j=0$ and $\exp(\lambda w_j)=1$, so sampling reduces to the original Gaussian distribution. Otherwise, we reweight the Gaussian probability by the normalized error weight:
\begin{equation}\label{eq:adjusted_prob} P'_t(x_j) \propto P_t(x_j) \cdot \exp(\lambda w_j), \end{equation}
where $\lambda$ controls the strength of error-aware adjustment. The exponential factor raises the probability of candidates frequently mis-ranked in the previous epoch under the current batch context, so the model revisits informative hard pairs while spending fewer updates on pairs with little additional ranking signal.

\subsection{Saliency-Grounded Quality Reasoning}

Corresponding to Step 2 in Figure~\ref{fig:framework}, after hard mini-batches are constructed, the policy is prompted to output both a scalar quality score and coordinate-grounded local evidence. Specifically, each response embeds bounding boxes $[x_1, y_1, x_2, y_2]$ in the $\langle$think$\rangle$ content and describes how the corresponding regions support or degrade the final quality judgment. These parsed boxes later serve as observable evidence for the format and saliency rewards, allowing spatial grounding to be optimized jointly with pairwise ranking fidelity as part of the training objective.

\subsection{Reward Calculation}

Corresponding to Step 3 in Figure~\ref{fig:framework}, once the policy has generated scores and coordinate-grounded reasoning, we compute three reward terms. The fidelity reward evaluates pairwise ranking consistency, the format reward enforces response structure and box geometry, and the saliency reward encourages evidence to align with perceptually important regions.
The format reward combines response-structure checks with box-geometry constraints, rewarding outputs that follow the required {\textlangle think\textrangle}/{\textlangle answer\textrangle} structure and contain valid, appropriately sized, and non-redundant evidence boxes. The fidelity reward derives pairwise preferences from MOS and compares them with each response score against the group-averaged scores of other images in the same hard mini-batch, rewarding predictions that preserve human quality ordering.

\begin{table*}[t]
\centering
\caption{Performance comparison of NR-IQA models trained on KADID-10K (SRCC / PLCC). Exceptions include VisualQuality-R1$^\dagger$ and FQD-R1$^\dagger$, which use a combined training set (KADID-10K and SPAQ). Best results in \textbf{bold}, second best \underline{underlined}.}
\label{tab:main_results}
\resizebox{\textwidth}{!}{
\begin{tabular}{l|cc|cc|cc|cc|cc|cc|cc|cc|cc}
\toprule
\multirow{2}{*}{Method} & \multicolumn{2}{c|}{BID} & \multicolumn{2}{c|}{CLIVE} & \multicolumn{2}{c|}{KonIQ} & \multicolumn{2}{c|}{SPAQ} & \multicolumn{2}{c|}{De-blurring} & \multicolumn{2}{c|}{Super-Res.} & \multicolumn{2}{c|}{De-hazing} & \multicolumn{2}{c|}{Image Gen.} & \multicolumn{2}{c}{Avg.} \\
  & S & P & S & P & S & P & S & P & S & P & S & P & S & P & S & P & S & P \\
\midrule
NIQE \cite{mittal2012making} & .515 & .527 & .450 & .494 & .421 & .439 & .676 & .683 & .360 & .376 & .194 & .135 & .343 & .482 & .533 & .560 & .437 & .462 \\
BRISQUE \cite{mittal2012no} & .522 & .528 & .314 & .362 & .385 & .400 & .614 & .624 & .389 & .380 & .210 & .163 & .242 & .468 & .497 & .541 & .397 & .433 \\
\midrule
UNIQUE \cite{zhang2021uncertainty} & .412 & .385 & .470 & .472 & .649 & .590 & .751 & .708 & .669 & .654 & .244 & .207 & .577 & .578 & .608 & .581 & .548 & .522 \\
MUSIQ \cite{ke2021musiq} & .327 & .280 & .284 & .325 & .473 & .435 & .720 & .666 & .656 & .563 & .309 & .283 & .458 & .455 & .494 & .434 & .465 & .430 \\
MANIQA \cite{yang2022maniqa} & .420 & .512 & .487 & .571 & .213 & .257 & .745 & .753 & .726 & .728 & .297 & .289 & .608 & .663 & .422 & .448 & .490 & .528 \\
\midrule
LIQE \cite{zhang2023liqe} & .677 & .680 & .719 & .726 & .684 & .652 & .815 & .814 & .797 & .712 & .447 & .430 & \textbf{.646} & .661 & .653 & .653 & .680 & .666 \\
Q-Align \cite{wu2023qalign} & .576 & .651 & .554 & .643 & .573 & .612 & .767 & .779 & .761 & .802 & .421 & .459 & .455 & .525 & .682 & .705 & .599 & .647 \\
DeQA-Score \cite{deqa_score} & .702 & .743 & .743 & .795 & .677 & .703 & .852 & .858 & .785 & .838 & \underline{.579} & \textbf{.589} & \underline{.643} & .688 & .738 & .790 & .715 & .751 \\
Qwen2.5-VL-Instruct-7B \cite{Qwen2.5-VL} & .711 & .725 & .733 & .760 & .754 & .810 & .848 & .854 & .820 & .852 & .495 & .504 & .458 & .553 & .735 & .810 & .694 & .734 \\
Q-Insight \cite{li2025qinsight} & .784 & .796 & .761 & .795 & .806 & .829 & .872 & .872 & .831 & .857 & .421 & .542 & .601 & .669 & .749 & .810 & .728 & .771 \\
VisualQuality-R1 \cite{wu2025visualquality} & .790 & .806 & .750 & .794 & .830 & .840 & .875 & .878 & .838 & .872 & .546 & .518 & .598 & .651 & .775 & .843 & .750 & .775 \\
VisualQuality-R1$^\dagger$ & .811 & \underline{.820} & \underline{.811} & \underline{.844} & .855 & \underline{.870} & \textbf{.913} & \textbf{.917} & .845 & \underline{.879} & .560 & .546 & .588 & .674 & .754 & .820 & .767 & \underline{.796} \\
\midrule
FQD-R1 & \underline{.812} & .811 & .787 & .842 & \underline{.858} & .849 & .898 & .882 & \underline{.859} & .874 & .574 & .539 & .631 & \underline{.690} & \underline{.782} & \underline{.851} & \underline{.775} & .792 \\
FQD-R1$^\dagger$ & \textbf{.822} & \textbf{.846} & \textbf{.826} & \textbf{.872} & \textbf{.865} & \textbf{.877} & \underline{.907} & \underline{.911} & \textbf{.861} & \textbf{.889} & \textbf{.583} & \underline{.562} & .632 & \textbf{.701} & \textbf{.812} & \textbf{.852} & \textbf{.789} & \textbf{.814} \\
\bottomrule
\end{tabular}
}
\end{table*}

\subsubsection{Saliency Reward}
Visual saliency highlights regions that attract human attention and exert greater influence on the overall perceptual impression~\cite{itti2001computational,liu2011visual,moorthy2009visual}. These regions may provide negative quality evidence, such as blur and overexposure, or positive quality evidence, such as sharp structures and well-preserved details. We therefore use saliency to guide the evidence boxes toward perceptually influential regions, enabling the model to associate local observations with its final quality judgment. Without manual annotations, we use BiRefNet~\cite{zheng2024birefnet} to compute a pixel-wise saliency map $S \in [0,1]^{H \times W}$, where higher values denote greater visual salience. In this paper, salient regions refer to areas with high responses in this saliency map. Based on this map, the saliency reward evaluates whether predicted boxes focus on perceptually influential regions. It consists of a coverage term and a variance term, which jointly encourage salient-region coverage while discouraging overly broad or saliency-crossing localization.

The coverage term encourages the predicted boxes to cover the salient regions of the image and is computed as:
\begin{equation}\label{eq:coverage_reward} r_{\text{coverage}}(\mathcal{B}_{i,k}) = \frac{\sum_{(u,v) \in \Omega(\mathcal{B}_{i,k})} S(u,v)}{\sum_{(u,v)} S(u,v)}, \end{equation}
where $\Omega(\mathcal{B}_{i,k})$ denotes the set of pixels covered by the union of predicted boxes. This term measures the proportion of total saliency mass covered by the predicted regions. Maximizing this term alone would encourage the model to include as many salient pixels as possible; at the extreme, drawing a box over the whole image would obtain the maximum coverage reward.

To reduce this tendency toward overly broad localization, we introduce a variance-based reward favoring boxes with homogeneous internal saliency values. For each predicted box $b_{i,k,j}$, the saliency variance is computed as:
\begin{equation}\label{eq:variance} \mathrm{Var}(b_{i,k,j}) = \frac{1}{|b_{i,k,j}|} \sum_{(u,v) \in b_{i,k,j}} \left(S(u,v) - \bar{S}(b_{i,k,j})\right)^2, \end{equation}
where $|b_{i,k,j}|$ denotes the number of pixels inside box $b_{i,k,j}$ and $\bar{S}(b_{i,k,j})$ is the mean saliency value within that box. A box spanning both highly salient and non-salient regions has high saliency variance, whereas a compact box lying mostly inside either a salient region or a non-salient region has lower variance. This design is important because quality distortions do not necessarily occur only in salient regions; the reward should therefore discourage saliency-crossing boxes rather than simply force every box into the most salient area. We define the variance reward as:
\begin{equation}
\label{eq:variance_reward}
r_{\text{variance}}(\mathcal{B}_{i,k}) =
\begin{cases}
\frac{1}{m_{i,k}} \sum\limits_{j=1}^{m_{i,k}}
\left(0.25 - \mathrm{Var}(b_{i,k,j})\right),
& m_{i,k}>0,\\
0,
& m_{i,k}=0,
\end{cases}
\end{equation}
where $0.25$ is the maximum possible variance of a normalized grayscale saliency map whose pixel values lie in $[0,1]$. The final saliency reward is then defined as:
\begin{equation}\label{eq:saliency_reward} r^{\text{saliency}}_k(x_i) = \alpha_1 \cdot r_{\text{coverage}}(\mathcal{B}_{i,k}) + \alpha_2 \cdot r_{\text{variance}}(\mathcal{B}_{i,k}), \end{equation}
where $\alpha_1$ and $\alpha_2$ are balancing coefficients. The two terms are complementary but impose different localization preferences. The coverage term encourages boxes to include more salient pixels, whereas the variance term discourages overly large boxes or boxes that cross saliency boundaries. As a result, high saliency reward is achieved when the predicted evidence boxes cover perceptually prominent regions while maintaining local saliency consistency.

Figure~\ref{fig:saliency_reward} summarizes this saliency reward computation by showing how predicted boxes are compared with the saliency map to obtain the coverage and variance terms.

\subsection{GRPO Update}
Corresponding to Step 4 in Figure~\ref{fig:framework}, the final policy objective jointly optimizes boundary-sensitive ranking and spatially grounded evidence generation. For the $k$-th response of image $x_i$, we define the total reward as:
\begin{equation}\label{eq:total_reward} r_k(x_i) = r^{\text{format}}_k(x_i) + r^{\text{saliency}}_k(x_i) + r^{\text{fidelity}}_k(x_i). \end{equation}
The three terms respectively encourage structurally valid evidence generation, saliency-aligned localization, and correct pairwise quality ordering. For each image $x_i$, the $K$ sampled responses produce a reward vector $r(x_i) = [r_1(x_i), r_2(x_i), \ldots, r_K(x_i)]^{\top}$. Let $\bar{r}_i$ and $s_r(x_i)$ be the mean and standard deviation of this reward vector. We standardize rewards group-wise to obtain the advantage:
\begin{equation}\label{eq:advantage} a_k(x_i) = \frac{r_k(x_i) - \bar{r}_i}{s_r(x_i) + \epsilon_{\mathrm{std}}}, \end{equation}
where $\epsilon_{\mathrm{std}}$ is a constant for numerical stability. The policy is optimized with GRPO using the group-normalized advantages:
\begin{equation}
\label{eq:grpo_objective}
\begin{aligned}
\mathcal{L}(\theta) = \frac{1}{B_mK} \sum_{i=1}^{B_m} \sum_{k=1}^{K}
\Bigg[\min\Bigg(
\frac{\pi_{\theta}(o_{i,k}|c, x_i)}{\pi_{\theta_{\text{old}}}(o_{i,k}|c, x_i)} a_k(x_i), \\
\text{clip}\Bigg(
\frac{\pi_{\theta}(o_{i,k}|c, x_i)}{\pi_{\theta_{\text{old}}}(o_{i,k}|c, x_i)},
1-\epsilon_{\mathrm{clip}}, 1+\epsilon_{\mathrm{clip}}
\Bigg) a_k(x_i)
\Bigg) \\
- \beta_{\mathrm{KL}} \cdot D_{\text{KL}}\Big(
\pi_{\theta}(o_{i,k}|c, x_i) \| \pi_{\text{ref}}(o_{i,k}|c, x_i)
\Big)\Bigg],
\end{aligned}
\end{equation}
where $\pi_{\text{ref}}(\cdot|c, x_i)$ is the reference policy obtained from the pre-trained LMM, and $\pi_{\theta_{\text{old}}}(\cdot|c, x_i)$ is the policy from the previous optimization step. Following standard GRPO practice, the Kullback-Leibler (KL) term is approximated by:
\begin{equation}\label{eq:kl_divergence} D_{\text{KL}}\left(\pi_{\theta} \| \pi_{\text{ref}}\right) = \frac{\pi_{\text{ref}}}{\pi_{\theta}} - \log\frac{\pi_{\text{ref}}}{\pi_{\theta}} - 1, \end{equation}
which constrains the updated policy from drifting too far from the reference model. The clipping parameter $\epsilon_{\mathrm{clip}}$ in Eq~\eqref{eq:grpo_objective} stabilizes updates, while $\beta_{\mathrm{KL}}$ controls KL strength.

\begin{figure}[t]\centering\includegraphics[width=\linewidth]{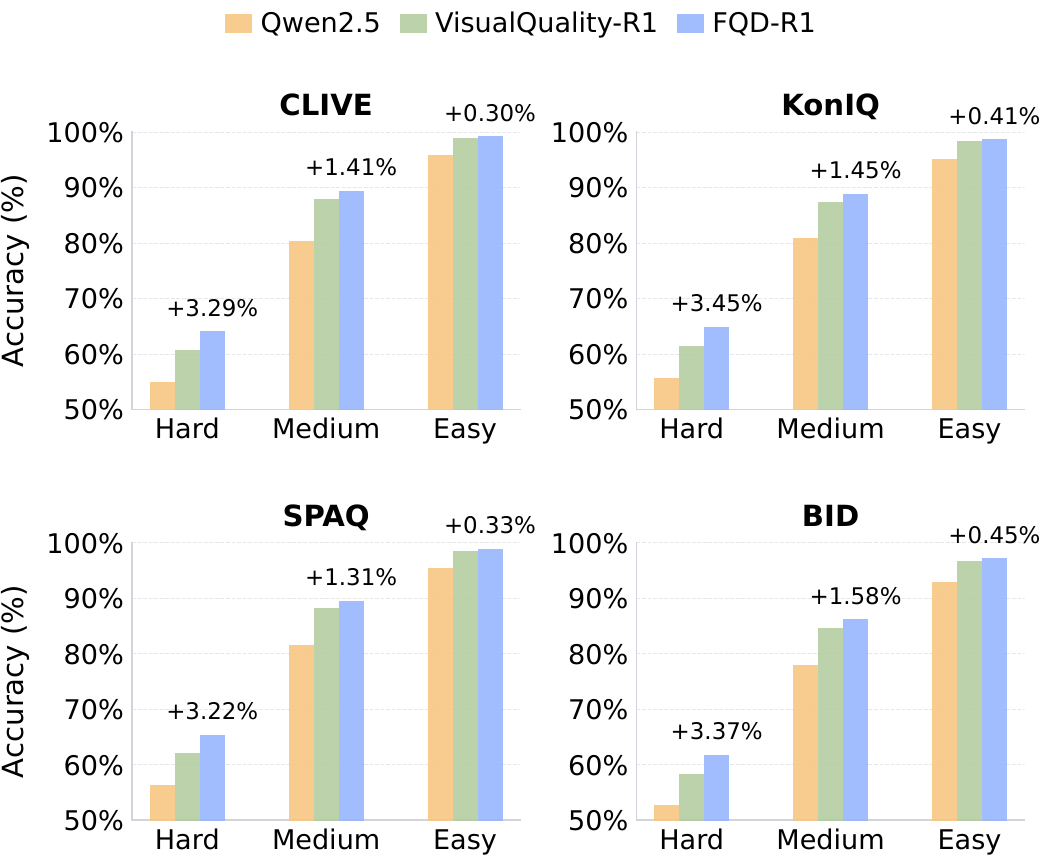}\caption{\label{fig:boundary_groups} 
Boundary-sensitive pairwise ranking accuracy on CLIVE, KonIQ, SPAQ, and BID. Image pairs are grouped by the absolute ground-truth quality difference $d$: Hard $(0,1]$, Medium $(1,2]$, and Easy $(2,4]$. Bars show the accuracy of predicting the correct quality order within each pair, and the numbers above FQD-R1 denote its accuracy gains over VisualQuality-R1. FQD-R1 achieves consistent improvements, with the largest gains on Hard near-boundary pairs.}
\end{figure}

\section{Experiment}
To verify FQD-R1, we perform extensive experiments spanning various distortion scenarios, ablation studies targeting critical design components, and thorough analysis of model behaviors.

\subsection{Experimental Setups}
We fine-tune Qwen2.5-VL-Instruct-7B~\cite{Qwen2.5-VL} using GRPO~\cite{deepseek-math} with LoRA~\cite{hu2022lora}. AdamW~\cite{loshchilov2017decoupled} is adopted with an initial learning rate of $1\times10^{-6}$ and linear decay. For GRPO, we sample $K=6$ responses per prompt and set the KL coefficient to $\beta_{\mathrm{KL}}=0.04$.

Training follows a two-stage curriculum. Stage 1 runs for five epochs using only the fidelity reward to establish coarse ranking ability. Stage 2 runs for another five epochs with the format reward, saliency reward, and ambiguity-aware hard-sample mining. We use $\sigma=\{0.65,0.55,0.45,0.35,0.25\}$ and $\lambda=20$. The format-reward parameters are $\tau_{\min}=0.05$, $\tau_{\max}=0.5$, $\tau_{\mathrm{IoU}}=0.07$, $\beta_{\mathrm{area}}=0.5$, and $\beta_{\mathrm{IoU}}=0.07$, while the saliency coefficients are $\alpha_1=0.8$ and $\alpha_2=0.3$. Training is conducted on 4 NVIDIA A100 GPUs with gradient accumulation of 4 and takes approximately 22 hours for 10 epochs.

\begin{table*}[t]
\centering
\caption{Component ablation of FQD-R1 on BID, CLIVE, KonIQ, and SPAQ. We evaluate four components under different combinations: coordinate-grounded evidence prompting (\textbf{Coord}), saliency reward with coverage and variance terms (\textbf{Sal}), MOS-localized Gaussian hard-sample mining (\textbf{Mining}), and epoch-level error-memory reweighting (\textbf{Memory}). Results are reported as SRCC/PLCC, with best and second-best values highlighted in \textbf{bold} and \underline{underlined}.}
\label{tab:ablation_srcc}
\resizebox{0.75\textwidth}{!}{
\begin{tabular}{l|cccc|ccccc}
\toprule
\multirow{2}{*}{Setting} & \multicolumn{4}{c|}{Components} & \multicolumn{5}{c}{SRCC / PLCC} \\
& Coord. & Sal. & Mining & Memory & BID & CLIVE & KonIQ & SPAQ & Avg. \\
\midrule
A1 & \cmark &  &  &  & .779/.788 & .752/.795 & .825/.834 & .874/.867 & .808/.821 \\
A2 & \cmark & \cmark &  &  & .794/.787 & .757/.800 & .832/.841 & .881/.870 & .816/.825 \\
A3 &  &  & \cmark &  & .802/.800 & .771/.824 & .840/.837 & .882/.872 & .824/.833 \\
A4 &  &  & \cmark & \cmark & .800/.799 & .774/.831 & .844/.840 & .887/\textbf{.884} & .826/.839 \\
A5 & \cmark &  & \cmark &  & .800/\textbf{.811} & .774/.831 & .841/.842 & .888/.875 & .826/.840 \\
A6 & \cmark & \cmark & \cmark &  & \underline{.805}/\underline{.807} & \underline{.785}/\underline{.836} & \underline{.847}/\underline{.843} & \underline{.891}/\underline{.882} & \underline{.832}/\underline{.842} \\
FQD-R1 & \cmark & \cmark & \cmark & \cmark & \textbf{.812}/\textbf{.811} & \textbf{.787}/\textbf{.842} & \textbf{.858}/\textbf{.849} & \textbf{.898}/\underline{.882} & \textbf{.839}/\textbf{.846} \\
\bottomrule
\end{tabular}
}
\end{table*}

\subsection{Main Ranking Performance}

\noindent\textbf{Single-Dataset Training.}
We first train NR-IQA models on the synthetic KADID-10K~\cite{lin2019kadid} set with a 6:2:2 content-independent split, and test them zero-shot on eight datasets covering digital imaging and post-processing distortions: BID~\cite{ciancio2010no}, CLIVE~\cite{ghadiyaram2015massive}, KonIQ-10k~\cite{koniq10k}, SPAQ~\cite{fang2020cvpr}, Liu13~\cite{liu2013no}, SRIQA-Bench~\cite{chen2025toward}, Min19~\cite{min2019quality}, and AGIQA-3K~\cite{10262331}.

Table~\ref{tab:main_results} shows that FQD-R1 achieves the best single-dataset average performance. LMM-based methods generally outperform handcrafted and discriminative deep baselines, while reasoning-oriented methods such as Q-Insight and VisualQuality-R1 further outperform score-regression or SFT-style LMMs. FQD-R1 obtains the highest average SRCC/PLCC of 0.775/0.792, improving over VisualQuality-R1's 0.750/0.775.

\noindent\textbf{Multi-Dataset Training.}
Our framework also supports multi-dataset training without perceptual scale realignment. Trained on KADID-10K and SPAQ, FQD-R1$^\dagger$ achieves the best average SRCC/PLCC in Table~\ref{tab:main_results}, reaching 0.789/0.814. Compared with VisualQuality-R1$^\dagger$, it improves the average SRCC/PLCC from 0.767/0.796 to 0.789/0.814, showing the effectiveness of ambiguity-aware memory learning and grounded reasoning in mixed-data training. FQD-R1$^\dagger$ offers stronger overall cross-dataset generalization, despite VisualQuality-R1$^\dagger$ performing better on a few individual datasets.

Figure~\ref{fig:qualitative_comparison} provides a qualitative example of this complementarity. Although VisualQuality-R1 also describes multiple local regions, it lacks precise spatial localization, which can lead to quality attribution errors, such as misidentifying bokeh as unwanted blur. In contrast, FQD-R1 provides traceable local quality evidence through saliency-aligned bounding boxes, enabling more accurate preference ordering.

\begin{figure}[t]\centering\includegraphics[width=\linewidth]{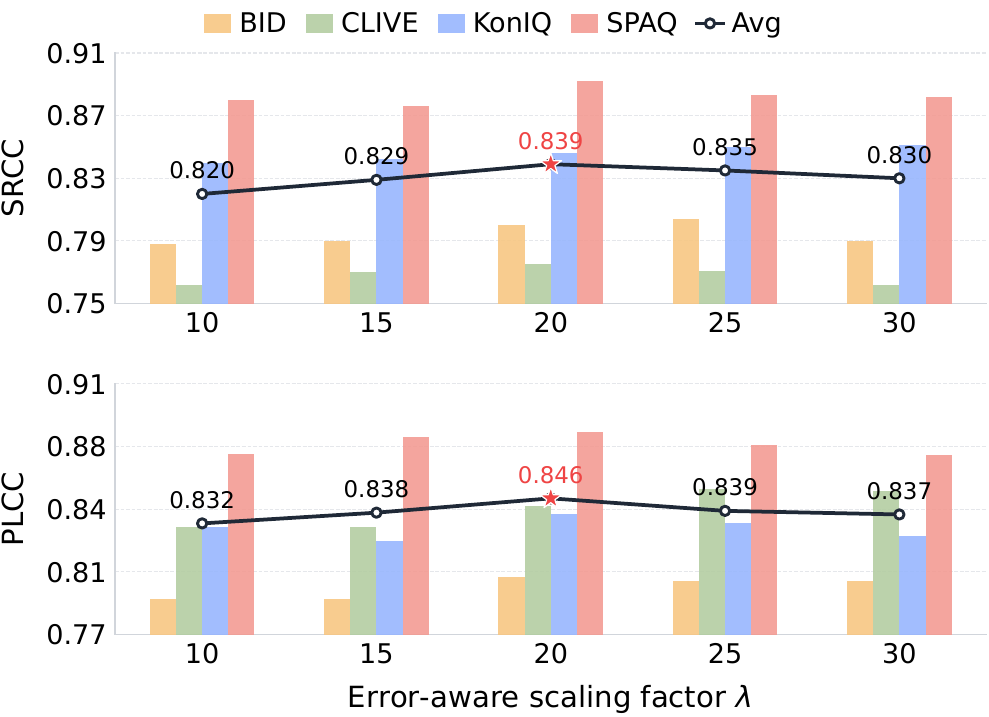}\caption{\label{fig:lambda_sensitivity} Sensitivity analysis of the error-aware scaling factor $\lambda$. Upper and lower plots show SRCC and PLCC on BID, CLIVE, KonIQ, and SPAQ, with average trends. The best averages occur at $\lambda=20$, indicating that moderate error-memory amplification improves hard-sample reuse without excessive sampling bias.}\end{figure}

\subsection{Ablation Study}

Table~\ref{tab:ablation_srcc} shows that MOS-based hard-sample mining brings the largest performance gain, confirming its central role in improving ranking accuracy. The full FQD-R1 further achieves the best average SRCC and PLCC by combining grounded reasoning, hard-sample mining, and memory-based refinement, indicating these components provide complementary benefits.

\subsection{Further Analysis}
\noindent\textbf{Boundary-Sensitive Ranking.}
To assess near-boundary discrimination, we group image pairs by the absolute ground-truth quality difference $d$ into Hard $(0,1]$, Medium $(1,2]$, and Easy $(2,4]$, and report pairwise ranking accuracy. As shown in Figure~\ref{fig:boundary_groups}, FQD-R1 consistently outperforms VisualQuality-R1 across all four datasets, with the largest gains on Hard pairs. This shows that the proposed hard-sample mining improves subtle quality comparisons that are often hidden by average SRCC/PLCC.

\noindent\textbf{Hyperparameter Analysis.}
We analyze the sensitivity of the second-stage hard-sample mining strategy to the error-aware scaling factor $\lambda$. We vary $\lambda$ while keeping the rest of the second-stage hard-sample mining configuration fixed. The scaling factor $\lambda$ controls how strongly the sampling probability is amplified for images that were frequently mis-ranked in the previous epoch. Figure~\ref{fig:lambda_sensitivity} shows that the choice of $\lambda$ affects the trade-off between emphasizing informative hard samples and over-focusing on a limited subset. $\lambda=20$ provides the best balance, achieving the highest SRCC of 0.839 and the highest PLCC of 0.846. This result suggests that a moderate error-aware amplification strength is sufficient to exploit the epoch-level error memory without introducing excessive sampling bias.

\section{Conclusion}
We presented a Fine-Grained Quality Decision framework for LMM-IQA and used it to train FQD-R1, addressing two persistent weaknesses of current methods: poor near-boundary discrimination and weak spatial evidence grounding. The ambiguity-aware memory module sharpens ranking sensitivity by repeatedly revisiting subtle, previously mis-ranked comparisons, while the saliency-grounded reasoning component grounds each quality verdict in localized perceptual evidence. Extensive experiments show that the unified reinforcement learning framework improves overall ranking performance and cross-dataset generalization, while the ablation results confirm that both ambiguity-aware mining and grounded reasoning contribute to the final gains.

\section*{Acknowledgments}
This work was supported by the National Natural Science Foundation of China under Grant 62401214.

\bibliographystyle{eg-alpha-doi}
\bibliography{ref}

\end{document}